%% file: preprint.tex
\documentclass[11pt]{article}

\usepackage[margin=1in]{geometry}
\usepackage{microtype}
\usepackage{graphicx}
\usepackage{placeins}
\usepackage{float}
\usepackage{booktabs}
\usepackage{array}
\usepackage{rotating}      
\usepackage{amsmath}
\usepackage{amssymb}
\usepackage[round]{natbib}
\usepackage[colorlinks, allcolors=blue]{hyperref}
\usepackage{indentfirst}
\usepackage{xcolor}
\graphicspath{{figures/}}

\providecommand{\tightlist}{\setlength{\itemsep}{0pt}\setlength{\parskip}{0pt}}

\title{All Strong Chess AIs Are Alike:\\ Evidence for the Platonic Representation Hypothesis}
\date{}

\author{
  David Litman\textsuperscript{1,$\dagger$},
  Terrence J. Sejnowski\textsuperscript{1,2,$\dagger$}
  \\[6pt]
  \normalfont\small
  \textsuperscript{1}Salk Institute for Biological Studies, La Jolla, CA
  \\
    \normalfont\small
  \textsuperscript{2}University of California San Diego, La Jolla, CA
  \\[4pt]
  \normalfont\small
  \textsuperscript{$\dagger$}Correspondence:
  \href{mailto:dlitman@salk.edu}{dlitman@salk.edu},
  \href{mailto:terry@salk.edu}{terry@salk.edu}
}

\begin{document}

\maketitle

\begin{abstract}
The Platonic Representation Hypothesis posits that as neural networks become more capable, their internal representations converge toward a shared model of the world that generated their data, regardless of architectures, objectives, or modalities. Chess is a natural testbed: positions have a ground-truth value, and public models differ widely in training data, training objective (human imitation, self-play, distillation), architecture (square-token transformers, a convolutional network, a transformer that takes the position as text), and size. We began with the hypothesis that outcome-trained networks would build better representations for recognizing blunders than imitation-trained ones. This prediction failed. The decodability of blunders from a model's activations follows playing strength, not training regime. We then directly tested the convergence of representations: (i) A single learned linear map stitches the early layers of one model into the late layers of another, including a convolutional neural network stitched with a transformer, and the stitched models remain strong. (ii) Highly similar attention heads are learned independently across square-token transformers. (iii) Two networks with different architectures and data grow increasingly aligned with each other as they train. Together, these results indicate that strong chess models, however built, converge on a shared internal representation of the board, evidence for the Platonic Hypothesis in a controlled domain. Whether expert human brains converge on the same representations is an important open question, with early brain imaging evidence suggesting they do.
\vspace{4pt}

Code and data: \url{https://github.com/David-31415/Sejnowski\_Litman}.

ChessformerLens: \url{https://github.com/chessformer-lens/chessformer\_lens}.
\end{abstract}

\section{Introduction}
\label{sec:introduction}

The Platonic Representation Hypothesis \citep{huh2024platonic} proposes that as neural networks scale in size and capability, their internal representations converge toward a shared statistical model of the underlying reality that generated their training data, regardless of differences in model architecture, training objective, or even input modality (such as vision versus language). Huh et al.~measure this convergence using mutual nearest neighbors, testing whether distinct networks place the same inputs close together in their representation spaces. In their account, three forces drive this convergence: as tasks and datasets grow broader, fewer internal representations can satisfy all constraints simultaneously; larger models are better equipped to discover that optimal shared structure; and gradient-based optimization favors simpler, more generalizable solutions. However, most existing evidence for this hypothesis comes from open-ended vision and language domains, where ground-truth capability is difficult to quantify cleanly and task objectives vary widely.

Chess has long been a go-to testbed for AI research because the game necessitates the sorts of judgment and complex reasoning that the field seeks to imbue computers with \citep{shannon1950chess, silver2017alphazero}. It suits this question for three reasons. First, there is a ground truth: every position has a definite game-theoretic value under perfect play, and engines like Stockfish approximate it closely, so move quality and playing strength can be measured objectively. Second, public chess networks perform the same task while differing across every dimension the Platonic Representation Hypothesis speaks to: training data (human blitz games, master games, self-play, and engine-annotated positions), objective (imitating human policies, matching MCTS search distributions and game outcomes, or predicting move win probabilities), scale (23M to 185M parameters), and architecture (encoders over square-tokens, a convolutional residual network, a transformer that takes the position as text), with full training checkpoints publicly available for key runs. Third, the game carries a rich abstraction hierarchy of human concepts, from squares to threats to tactics to strategy, to compare against a model's internal feature space \citep{litman2026deeper}.

Furthermore, chess helps bridge artificial and human cognition. Models like Maia-3 \citep{monroe2026chessformer} and DSC 150M are trained directly to imitate human play across skill levels. In contrast, self-play engines like Leela Chess Zero (T82, BT4, and Leela CNN; \citealp{monroe2024mastering}) and engine-supervised models like DeepMind's ``Searchless'' model (from their work \emph{Grandmaster-Level Chess Without Search}, search being a lookahead tree; \citealp{ruoss2024grandmaster}) learn without human behavioral targets. Comparing these model families tests whether human-like conceptual structures emerge only when imitating human behavior, or whether any sufficiently capable system---biological or artificial---must discover the same underlying game geometry.

We began this investigation with a specific mechanistic hypothesis: that models trained via reinforcement learning or explicit outcome signals (such as Leela T82) would develop richer internal representations for recognizing and suppressing blunders than models trained via supervised imitation of human policies (such as Maia). Because imitation learning trains exclusively on positive examples of moves actually played, bad moves lose probability mass only indirectly through softmax normalization; by contrast, outcome-based training exposes the network to direct game-theoretic consequences, providing an explicit negative signal to inhibit attractive but losing moves. The prediction failed, leading us to test convergence directly with stitching, matching structures, training checkpoints, and nearest neighbors.

Our code and data are available on \href{https://github.com/David-31415/Sejnowski_Litman}{GitHub}, with the ``Lichess Blunder Dataset'': a curated set of 12,500 blunders labeled with information like player Elo and alternative good moves.

We also release \href{https://github.com/chessformer-lens/chessformer_lens}{\textbf{ChessformerLens:}} an open source library and interactive app for understanding chess transformers. It provides the efficient tooling for caching activations, hooking and running different chess models, and comparing residual streams, which we relied on in our experiments \citep{litman2026lens}.

\section{Background}

\subsection{Representations and the Platonic Representation Hypothesis}

In this paper, a \textbf{representation} is the activation vector produced in a layer, or across a network, for a given chess position as it passes through the model. We test for the convergence that the Platonic Representation Hypothesis predicts (Section~1) in three complementary forms: \textbf{shared neighbors} (whether distinct models group the same board positions near one another in their representation spaces), \textbf{stitching} (whether early layers of one model can linearly map into late layers of another while preserving strong play), and \textbf{matching units} (whether independently trained models develop analogous circuits, such as attention heads tracking knight moves or queens).

\subsection{Notation}

\begin{itemize}
\tightlist
\item
  \textbf{representation} --- the representation of an input is a high dimensional vector representing it either in a specific layer or in the whole model. As the input to a feed forward model propagates through, it sequentially activates each layer and the representation evolves until it reaches the output.
\item
  \textbf{LmHn} --- the convention denoting: layer m, head n in a transformer.
\item
  \textbf{residual stream} --- the shared communication channel that attention and MLP sublayers of a transformer \citep{vaswani2017attention} additively read from and write into.
\item
  \textbf{hook point} --- a given depth from which to read the residual stream's content. This includes the input embedding, the post-attention and post-MLP points, and the final encoder output.
\item
  \textbf{checkpoint} --- a saved version of the model at a specific point in its training.
\item
  \textbf{policy} --- the network's output distribution over all possible moves. For a single move it is used to refer to the probability of playing it.
\item
  \textbf{Elo} --- ``Elo'' is a scalar that is used across the world to estimate a human player's competitive chess strength. An intermediate player might have an Elo of 1200, a local champion might have an Elo of 2100, and a grandmaster must have a minimum 2500 Elo. However, online ratings such as those in our data run significantly higher. Maia-3 models take it as an input and ``Maia 2400'' means Maia-3 with that rating input.
\item
  \textbf{chess points evaluation} --- we use the metric of points to describe the evaluation of a position in a chess game. A point is its own unit but it roughly compares to the value of one pawn. Calling a position +3.5 (for white) is to say white has a 3.5 point advantage over black, and saying a move costs 0.8 points means it changes the evaluation by 0.8 points against the mover. You cannot improve the evaluation in a single turn because an accurate evaluation already assumes perfect play.
\item
  \textbf{blunder} --- a very bad chess move that significantly worsens one's position. For our purposes the move must drop the evaluation of the game for the mover by 3 or more points.
\item
  \textbf{chessformer} --- a transformer based chess model, typically but not always one whose tokens correspond to one of the 64 chess squares.
\item
  \textbf{strength} --- the average number of points a model loses per move. Even the very best models lose about a tenth of a point per move as one averages out (one can only lose points not gain points in a move).
\item
  \textbf{one-hot board} --- the representation of a position as 64 one-hot-vectors where each vector corresponds to a square and what piece sits on it. It is used as an input baseline since every network takes the same position as input, which may inflate results.
\end{itemize}

\subsection{Model Training}

We used a diverse set of chess models that differ in strength, training (e.g.~amateur human moves or top chess engine moves), training scheme (e.g.~reinforcement learning or supervised learning), architecture (e.g.~transformer or convolutional neural network), and the size and dimensions of the model. Full details of each model are given in Table~1 in the Appendix.

Leela CNN was trained with \emph{reinforcement learning (RL)} and \emph{self-play}. Leela T82 and Leela BT4 were trained by \emph{supervised learning} on self-play games from earlier Leela runs, with the same targets. 

\emph{Reinforcement learning} is an online search method for finding an optimal solution by trial and error. Using reward prediction error, RL learns a value function for board positions. Early learning takes place when the agent accidentally delivers checkmate. Simple concepts like the number of pieces on one side are learned early and gradually refined. AlphaZero \citep{silver2017alphazero} is an example of how RL coupled with self-play can achieve high levels of performance.

\emph{Imitation}.   Maia models and DSC 150M were trained from human games. The performance of these models can be expected to resemble human play. Outcome training gives a direct negative signal for losing moves, and imitation's policy target doesn't.

\emph{Supervised Distillation}.  The Searchless model we use was distilled from Stockfish, the strongest chess engine. It tokenizes positions as 77-character text strings rather than 64 square tokens. Distillation trains a ``student'' model to mimic a stronger ``teacher'' so that it can play well without search. The supervision isn't the single best output but the win probability of each possible move, which has more information. 

Leela T82 Early is the earliest published checkpoint of Leela T82, saved at step 29,000 of 7,464,000 training steps; it plays about as well as Maia 2400 (0.28 against 0.30 points lost per move).  Comparing these two models dissociates how a model was trained from how strong it is.

\section{Related Work}

\emph{Representation similarity:} \citeauthor{huh2024platonic}'s \citeyear{huh2024platonic} work was the inspiration for our paper. The difference between their focus and ours is that they test the hypothesis in open-ended vision/language settings, where capability has to be approximated. Chess has the desiderata in Section~1, which allow us to test convergence under more controlled conditions. \citet{sucholutsky2023aligned} survey representational alignment writ large: across cognitive science, neuroscience, and machine learning. They note that comparing representations has become a problematically unregimented but growing field. They propose a general formalism: two systems with purposefully chosen data they represent, the measurement system and how to elicit representations to measure, an optional embedding, and an alignment function that scores their similarity.

\emph{Chess Interpretability:} The Google DeepMind team, with \citet{mcgrath2022alphazero}, published one of the first ``chess interpretability'' papers: ``Acquisition of Chess Knowledge in AlphaZero.'' They sought to test new mechanistic interpretability ideas from language models on their AlphaZero; it served as an ideal independent test of those findings since it was never trained on human data, controlling for the most complicated confounds for why AI models tended to contain human interpretable features. They used simple linear probes to show, for one, that the concept of the ``bishop pair'' is represented in the network the most clearly in very late training points in middle to late layers. In other work, \citet{jenner2024lookahead} found that the Leela T82 model we have examined learns to compute ``looking ahead'' and represent optimal future moves which guide its play. \citet{karvonen2024chessgpt} found that a language model trained on chess game transcripts has a linearly decodable board state. \citet{litman2026deeper} recently studied the Maia family models, created by \href{https://csslab.cs.toronto.edu/}{UToronto CSSLab}, to gain insight into how a network might reflect its capability level. That paper used ablation runs to examine how changing the conditioned skill of Maia altered its computations; higher Elo conditioning led to computations being routed to deeper attention layers of the model for all types of moves, but especially forcing tactics.

\emph{Common features across models:} Chris Olah \citep{olah2020zoomin} postulates that similar features (meaningful representations the network computes with) form across different models and tasks. His work at the time deeply examined vision models and, for this purpose, curve detection neurons. One broad takeaway of such a hypothesis is that in studying neural networks we may not need to start from scratch so often, but instead hunt for shared features as we do in biology with shared physical features across species. \citet{dravid2023rosetta} extend this by describing algorithms to find a dictionary of similar ``rosetta neurons'' across vision models: any neurons that have strongly correlated activations pooled over many inputs. \citet{olsson2022induction} found induction heads across text based transformer models: a tiny circuit composed of two self-attention heads that locates an earlier occurrence of a token and copies the token that followed it.

\section{Methods}

\subsection{Gathering ``real'' blunders}

We wanted to see how models recognize and process bad moves compared with good moves and control for other variables like board position. To gather such a set of moves and accurately categorize ``blunders'', we first downloaded a large dataset of blitz games from September 2026 played on the online chess website Lichess.org. The database has labels for every position in the game and its evaluation in points. We selected for moves in a position that dropped the evaluation for the mover 3 or more points (roughly the value of a minor piece, so a decisive error). We also required the position before the move to be within 4 points of equal because otherwise we might have data from a totally winning position in which the player misses the game-ending move, which we do not consider a blunder. Each blunder was chosen from a different game. Afterwards, we had a Stockfish engine double check the Lichess data: it searched 12 half-moves ahead (depth 12), and scored every legal move by the points it loses against the best move, and a blunder had to, again, lose 3 or more. Almost half of the candidate moves were dropped (11,779 of 27,500) in this test. We also used Stockfish to find the good moves in the position (those that did not lose more than 0.2 points). We ran a few other processing steps like recording the Elo range of the player and defining the blunder as greedy (a capture of a piece worth at least the piece that moves) or careless until we had a thorough database of 12,500 chess blunders and alternative good moves sorted into five Elo bands of 2,500 each (Figure~1).

\begin{figure}[ht]
  \centering
  \includegraphics[width=1.0\textwidth]{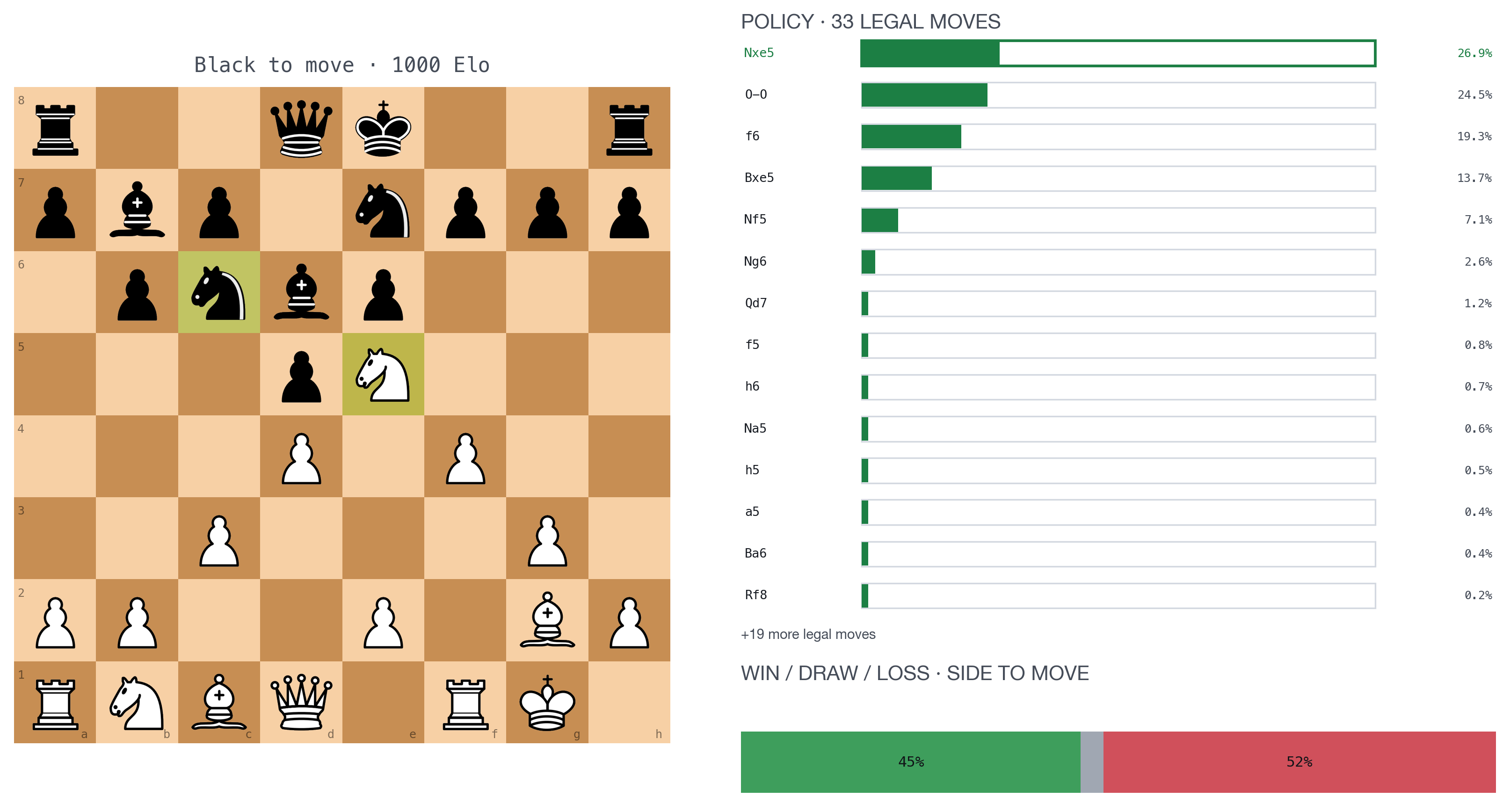}
  \caption{Here is an example of a selected blunder, with the policy given by a model that plays at 1000 Elo strength. Black to play. The model's top move at 26.9\%, boxed in green, takes the white knight on e5 with the black knight, but that misses that white can take back with the pawn on f4 and trap the black bishop.}
  \label{fig:example_blunder}
\end{figure}

\subsection{Measuring ability to differentiate between blunders and good moves}

To test the hypothesis that different training regimes would lead to different representations of blunders and good moves, we build ``Blunder Probes'': small linear classifiers that read a layer's activations and try to differentiate a blunder from a good move. For an intuitive explanation, we consider the representation of a move to be a dot in the high dimensional space the model computes in. The probe does its best to find a hyperplane boundary that separates the high dimensional points for good moves from the points for bad moves; the better we can do that, the more we say the layer has information to differentiate these moves. This measures decodability only; we did not test whether the model uses this knowledge. This was loosely inspired by the methods in \citet{mcgrath2022alphazero}. We used the scikit-learn library \citep{pedregosa2011scikit} with 2,000 positions at an 80/20 train/test split, split by position so no board is on both sides. Specifically, the probe takes in the residual at the move's from-square and to-square and uses logistic regression on balanced classes and an L2 penalty with C=0.001, where C is the inverse of the penalty's strength. The test is scored by Receiver Operating Characteristic (ROC) area under curve (AUC).

\subsection{Positions and playing strength}

We take 3,000 mostly middlegame positions with white to move from players rated 440 to 3043. All are used for similarity score $\rho$ (explained in section~\ref{sec:alignment-methods}), and on 1,000 of them Stockfish at depth 12 scores each model's move by the points it loses compared to the best move, for a strength metric. We cap loss at 10 points since a missed checkmate traditionally is counted as minus 100 points which skews our data. Averaging these gives us a strength rating for each model.

\subsection{Measuring representational alignment between models}
\label{sec:alignment-methods}

The following is the process used to compare two models' representational alignment, adapted from \citet{huh2024platonic}. First we describe which vector we take from each model. Then we explain how we use those vectors to measure the similarity of two models.

For a given position, we take the residual stream after the middle layer of the model. For most models, that is a 64 (one per square token) $\times$ $d_{\text{model}}$ (the width of the model) matrix, which we flatten as one vector; $d_{\text{model}}$ differs between models. For Leela CNN we take the output of its middle block, taken as 64 square tokens. For Searchless we take its 77 position tokens, with its first legal move appended since the model needs a move to run. Huh et al.~choose instead to reduce each input to one token per layer. As they do, we clip values beyond the 0.95 quantiles and normalize each vector. This is done for $n$ = 1,000 positions.

For each position we take its $k$ = 10 nearest neighbors in each model: the 10 other positions whose vectors have the largest inner product with its own. \textbf{The similarity score, $\rho$} is the proportion of those 10 neighbors that the two models share, averaged over the positions and then over three separate samples of 1,000 positions. This way we measure similarity without needing the models to work in the same basis or dimension. Some similarity comes simply from both models taking the same board as input, so we score the one-hot board as if it were a model: each position becomes a vector of 0s and 1s for which piece occupies which square, plus the castling rights, and its neighbors are found the same way. The one-hot board's score against a model is the input baseline for that model.

We use the middle layers because they have a mixture of embedding information and goal or output information, which is where we would most expect to find a universal representation. Huh et al.~instead take the best-scoring pair of layers; in our models that pair often falls on the first layers, where every model still resembles the one-hot board. Notably, interpretability work such as Anthropic's J-Lens \citep{gurnee2026workspace} also finds the most interpretable ``global workspace'' representations between the first third of the layers and the last few.

We use mutual nearest neighbors instead of another metric such as CKA \citep{kornblith2019similarity} because with the latter, the score at the middle layers was dominated by signal that just corresponded to the one-hot board.

\vspace{1mm}
\emph{Stitching:} Following \citet{bansal2021stitching}, we stitch together early layers of model A with late layers of model B (Figure~4) to determine how similar their representations are based on whether the stitched model plays well. The map is one linear transformation from A's width to B's width trained by ridge least squares: $X$ is A's activations at the stitching layer, $Y$ is B's own activations at its stitching layer on the same positions, and $W = (X^\top X + \lambda I)^{-1} X^\top Y$. It is fit on 2,000 positions and played on the other 1,000. The stitching layer is the middle of each model, the same layer used for $\rho$: after layer 4 of 8 in Maia, 8 of 15 in the T82 models and BT4, 8 of 16 in DSC 150M, and block 12 of 24 in Leela CNN. The map has a bias term and is shared by the 64 squares, and $\lambda$ is $10^{-3}$ times the mean diagonal of $X^\top X$. As controls, two other inputs go through the same fit in place of A's early layers: the one-hot board, and an untrained T82 (randomly initialized, three seeds).

\vspace{1mm}
\emph{Matching attention heads across models:} Following Rosetta Neurons \citep{dravid2023rosetta}, we match attention heads across models by correlating their 64 $\times$ 64 attention patterns on the same 100 positions. Two heads are matched when each is the other's best match, and as a baseline we shuffle the second model's positions and correlate again.

\vspace{1mm}
\emph{Training checkpoints:} We measure $\rho$ between nine T82 checkpoints (steps 29,000 to 7,464,000) and the final Leela CNN network, with an untrained Leela CNN (the first checkpoint of its run) as a control, and then the reverse with seventeen Leela CNN checkpoints against the final T82, with an untrained T82 (its architecture, randomly initialized) as a control. The board with each square as a one-hot vector describing its occupant is also scored against every checkpoint. Four networks from earlier restarts of T82's run are included since nothing before step 29,000 is published.

\vspace{1mm}
\emph{Software:} Maia-3, Leela T82, Leela BT4 and DeepMind Searchless were loaded, cached and hooked through our \textit{ChessformerLens}, which gives all four the same interface. We also explored them interactively in its app, where attention heads can be viewed on the board and ablated one at a time. DSC 150M and Leela CNN were loaded separately.

\section{Results}

We chose this diverse selection of chess models because we wanted models that all perform the same task but differ in every way that might shape what they learn to represent, allow for controlled one on one comparisons, and allow us to track how a model's representations evolve as it trains. For a description of each model and its features see the Appendix.

\subsection{Different training, different architecture, different modality, similar blunder recognition trajectories}
\label{sec:blunder-recognition}

\begin{figure}[!ht]
  \centering
  \includegraphics[width=0.45\textwidth]{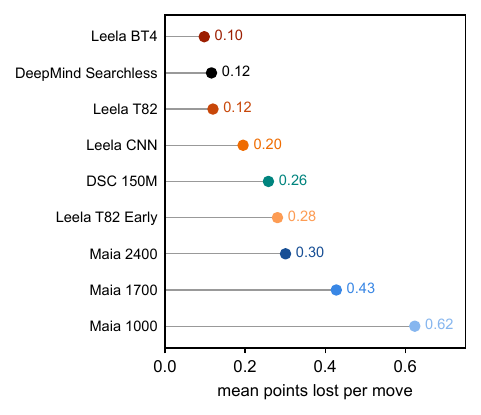}
  \caption{How strong is each model? The strength we recorded for each model as mean points lost by the top move, measured on the same 1,000 positions as in Table~\ref{tab:models} in the appendix; lower points lost means higher strength.}
  \label{fig:strength}
\end{figure}

We fit blunder probes and measured AUC at every hook point of every model. We expected to find different maximum AUC values or growth trajectories between outcome trained and imitation trained networks. Surprisingly, we found that this prediction does not hold up. In fact, the maximum AUC value per model depended almost entirely on strength (Figures~2 and~3).

\begin{figure}[!ht]
  \centering
  \includegraphics[width=0.9\textwidth]{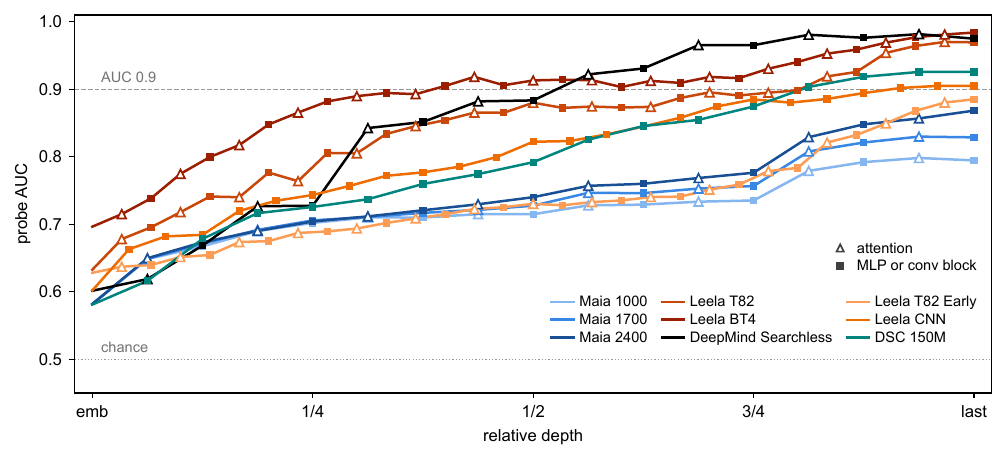}
  \caption{When is the blunder recognized? The evolution through depth of how well the model can differentiate blunders from good moves. The Maia class of models rises slowly with depth, and never reaches AUC=0.9. The Leela class of models and Searchless rise more quickly and all reach that threshold, with Leela BT4 reaching it before halfway through its forward pass. Leela T82 Early is an early checkpoint that tracks with the Maia models. DSC 150M, the second imitation model, reaches 0.93.}
  \label{fig:blunder_probes}
\end{figure}

Notice that the stronger the model is, the higher its AUC at the final layer. There is a strong correlation between these blunder probes' max AUC and the strength measured above (rank correlation +0.98 over the nine models, and +0.96 over seven networks when the three Maias are counted once), but not between self-play and imitation based models: notice how Leela T82 Early's trajectory is so similar to Maia 2400's. DSC 150M, the second imitation model, loses 0.26 points per move and reaches an AUC of 0.93, slightly above the stronger Leela CNN (0.91). This is the one pair out of order, and their intervals overlap. DSC's AUC is also above that of Maia 2400 (0.87) and Leela T82 Early (0.89), the two models closest to it in strength. Also note that the Maia (at 1000, 1700, 2400 Elo) trajectories follow their relative strengths. The reason the values start above chance is that their inputs (often a "from square" and "to square") can contain information about a move by themselves. For example, moving from square b1 to square c3 almost always is done by a knight in the opening. As a control, probes refit with shuffled labels fell to chance (0.48 to 0.50).

\subsection{Stitching the early layers of one model into the late layers of another}

After this counterintuitive result, we hypothesized that the equal readings across models of equal strength may mean they all learn the same representation, despite their varying in so many respects. If all the models represented the chess domain similarly, we could have evidence for the Platonic Representation Hypothesis.

We test this first by stitching: if two models represent positions in the same way, the early layers of one should work with the late layers of the other through a simple linear map. We also compared which positions each pair of models places closest together, which is reported in the Appendix (Figure~\ref{fig:alignment_matrix}).

\begin{figure}[!ht]
  \centering
  \includegraphics[width=0.8\textwidth]{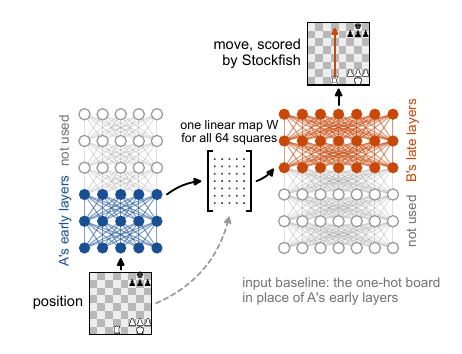}
  \caption{A visual schematic explaining how the stitching procedure works and what outcome is measured. The linear map $W$ was trained to stitch A's early layers with B's later layers, forming a stitched model.}
  \label{fig:stitching_schematic}
\end{figure}

A stitched model plays close to as well as its weaker source model. The median stitched model loses only 0.05 more points per move than its weaker source model, while feeding the one-hot board to the late layers loses 0.84 to 1.81 more (each model's strength alone is in Figure~2). The convolutional Leela CNN stitches well too: its early layers into T82's late layers lose 0.19 points per move, about what Leela CNN loses alone (0.20; Figure~5), though short of T82 alone (0.12).

The baseline for stitching is the one-hot board. We run it as if it were a model's early layers, to control for how well the late layers can play from the board alone. A harder control is an untrained T82, which passes the board through the same architecture with nothing learned. Stitched into the six models it loses 1.02 to 1.91 points per move (three seeds, which differ by at most 0.06), somewhat less than the one-hot board into five of the six (1.14 to 2.01), and far more than any pair of trained models (0.13 to 0.72).

\begin{figure}[!ht]
  \centering
  \includegraphics[width=0.5\textwidth]{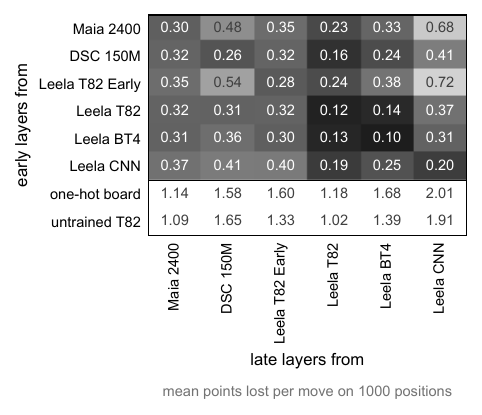}
  \caption{The median stitched model built from two different models loses only 0.05 points per move more than its weaker source model (a model stitched to itself already loses 0.10 to 0.30 points). The values are strength (mean points lost per move). Darker represents a stronger model that loses fewer points per move. The bottom two rows are the controls: the one-hot board and an untrained T82 (mean of three seeds) in place of the early layers.}
  \label{fig:stitching}
\end{figure}

\FloatBarrier
\subsection{Matching attention heads in four square-token transformers}

\begin{figure}[!ht]
  \centering
  \includegraphics[width=0.49\textwidth]{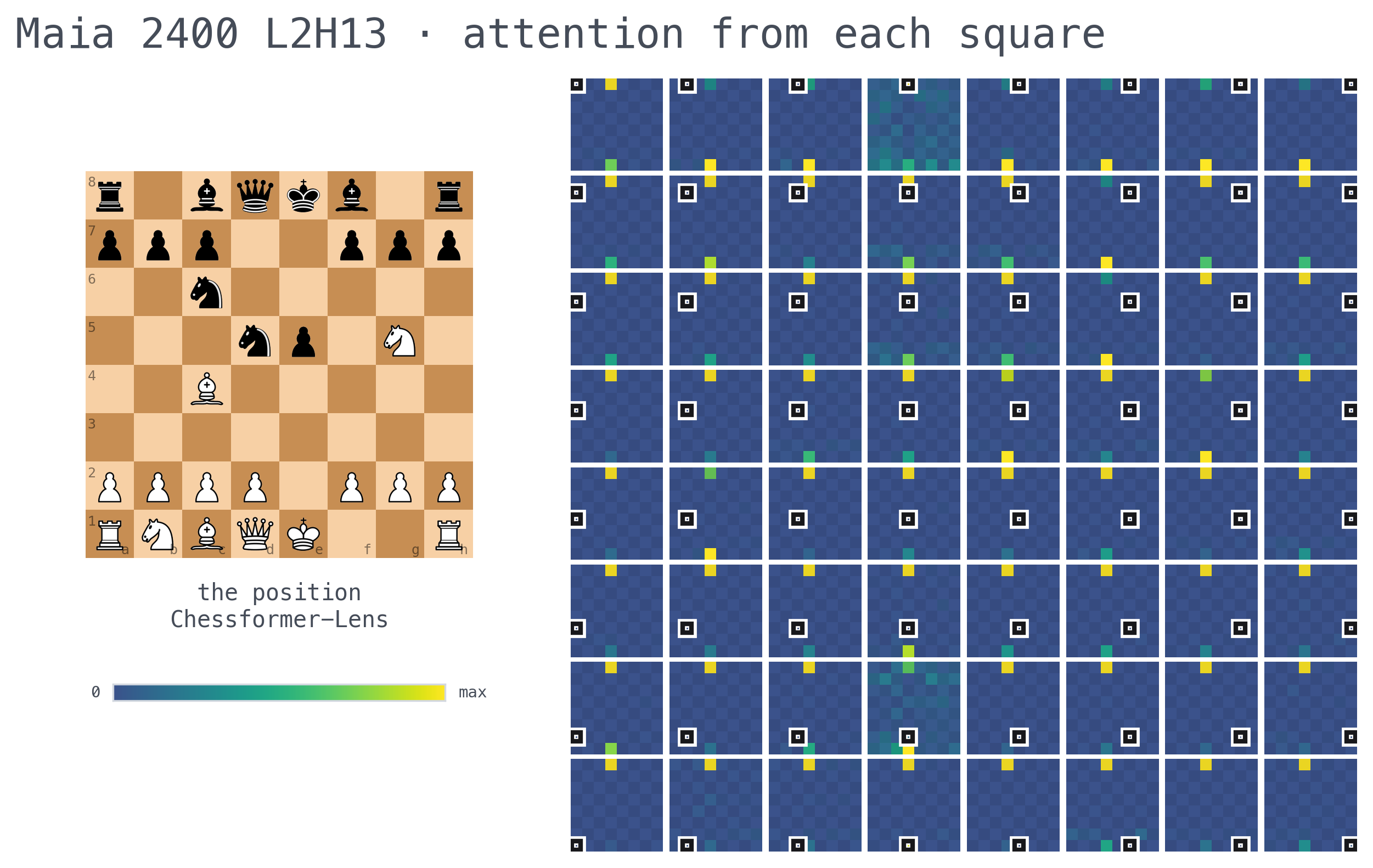}
  \hfill
  \includegraphics[width=0.49\textwidth]{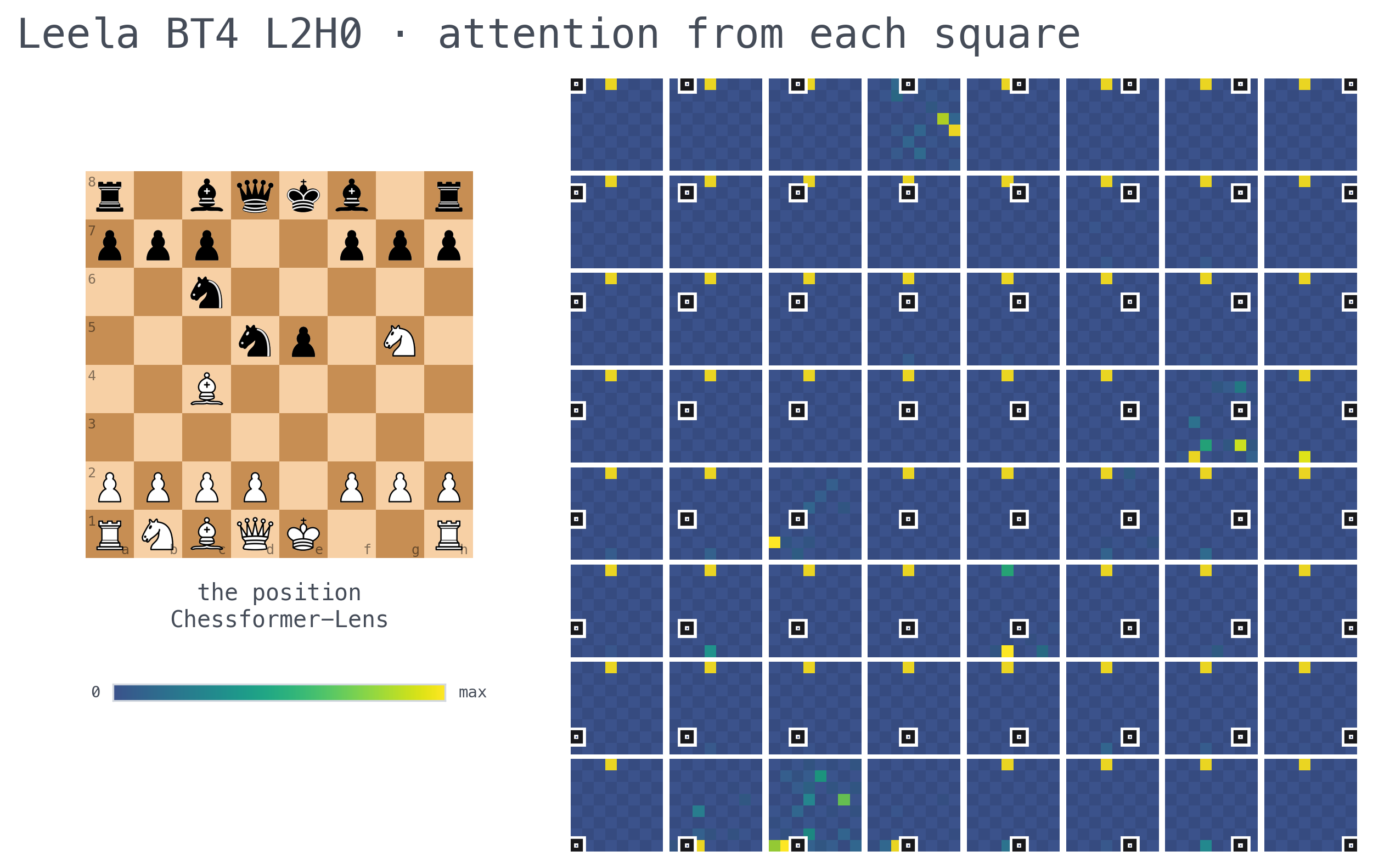}
  \caption{Attention head maps from each square of the 8x8 board for the queen heads: Maia 2400 L2H13 and Leela BT4 L2H0. We visualize the attention maps from a square corresponding to the 8x8 board so we can naturally view the attention heads on any position, with color representing the strength of the softmaxed semantic plus positional attention maps using ChessformerLens's \texttt{plot\_attention\_atlas}. Max refers to each individual attention board's maximum. From almost every square both heads attend to the black queen on d8. On this position the two maps correlate 0.77, and 55\% of their attention is allocated to the same square pairs.}
  \label{fig:queen_heads}
\end{figure}

Across the four square-token transformers we compared, we find similarity in the learned attention patterns. The clearest case is a ``queen detecting head'' found in all four, Maia 2400, Leela T82 Early, Leela T82 and Leela BT4 (Figure~\ref{fig:queen_heads}): together, 80\% of their attention is allocated to queens, which occupy only about 2\% of squares on average. The four heads' attention patterns correlate 0.90 with each other over 100 positions, and shuffling the board so we are not just comparing where the queen is gives a control value of 0.17. Of all 61,440 pairs of a Maia head with a BT4 head, Maia 2400's L2H13 and Leela BT4's L2H0 are the most alike (correlation 0.91). This queen head is allocentric, meaning the reference frame is positions on the board.

Attention heads that capture knight move patterns, also described in \citet{litman2026deeper}, are numerous in every one of these four models too (note that these piece shaped attention heads are fully learned). Their atlas is something quite remarkable that chess lovers will appreciate: from each square, the head attends to the squares a knight's jump away (Appendix, Figure~A1). Leela BT4's L7H4 best matches Maia 2400's L4H9 (correlation 0.86, 0.78 shuffled, 76\% along knight moves), higher than 99.98\% of the Maia-BT4 head pairs. Most of that match stays despite shuffling the positions, since a knight head attends along the same fixed jumps on any board. They are egocentric, meaning the reference frame is centered on their square. The knight match shows that both models learned the same fixed pattern, and the queen heads, whose match falls to 0.17 when shuffled, are the evidence that depends on the position.

This lends further evidence to the theory that universal features are found across different sorts of networks, such as the ubiquitous edge detectors and curve detectors in vision models, and adds support that models converge to build similar representations \citep{olah2020zoomin, dravid2023rosetta}.

\FloatBarrier
\subsection{Runs converge as they increase capability}

\begin{figure}[!ht]
\centering
\begin{minipage}[c]{0.60\textwidth}
  \includegraphics[width=\linewidth, trim=6 15 12 28, clip]{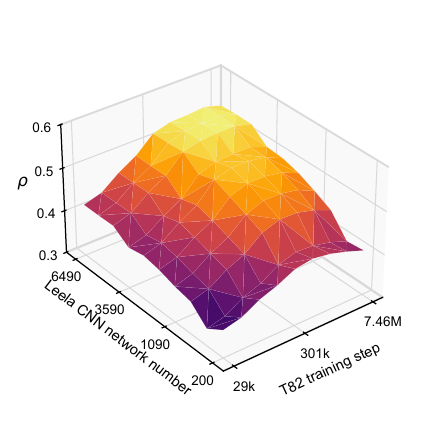}
\end{minipage}\hfill
\begin{minipage}[c]{0.37\textwidth}
  \caption{Similarity score $\rho$ between every T82 checkpoint and every Leela CNN checkpoint, at the middle layers. The two networks are most alike when both are trained (0.53) and less alike when one is still early in its training (0.40 and 0.42). Leela CNN's first seven networks are left out: the first is randomly initialized, and the next six are still learning the game. The full training curves, with untrained controls, are in Figures~\ref{fig:checkpoints_t82_t60} and~\ref{fig:checkpoints_t60_t82}.}
  \label{fig:checkpoints_surface}
\end{minipage}
\end{figure}

\begin{figure}[!ht]
\centering
\begin{minipage}[t]{0.48\textwidth}
  \vspace{0pt}
  \centering
  \includegraphics[width=\linewidth]{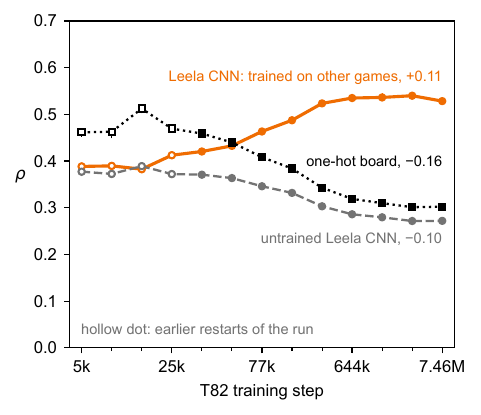}
  \caption{T82 training checkpoints against the convolutional network Leela CNN and a control of untrained Leela CNN, the first network of Leela CNN's run, which is almost surely randomly initialized. T82's alignment with Leela CNN increases, 0.42 to 0.53, and its alignment with untrained Leela CNN decreases, 0.37 to 0.27. Its alignment with the one-hot board (black, dotted) also decreases, 0.46 to 0.30. Hollow dots are networks from earlier restarts of T82's run, and all three changes are measured from the first filled dot (step 29,000).}
  \label{fig:checkpoints_t82_t60}
\end{minipage}\hfill
\begin{minipage}[t]{0.48\textwidth}
  \vspace{0pt}
  \centering
  \includegraphics[width=\linewidth]{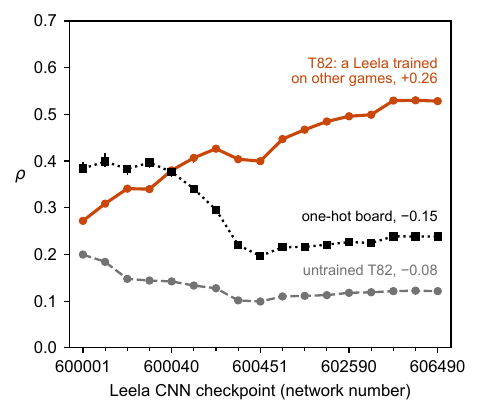}
  \caption{Leela CNN training checkpoints against the transformer network T82 and a control of untrained T82, which is T82's architecture, randomly initialized. Leela CNN's alignment with T82 increases, 0.27 to 0.53, and its alignment with untrained T82 decreases, 0.20 to 0.12. Its alignment with the one-hot board (black, dotted) also decreases, 0.38 to 0.24.}
  \label{fig:checkpoints_t60_t82}
\end{minipage}
\end{figure}

As Leela T82 trains, its alignment with a convolutional Leela model trained on entirely different data increases, and vice versa. Over T82's training its $\rho$ with the final Leela CNN rises from 0.42 to 0.53, and over Leela CNN's training its $\rho$ with the final T82 rises from 0.27 to 0.53. Neither becomes more aligned with the other's untrained network: over the same training, $\rho$ with an untrained Leela CNN falls from 0.37 to 0.27, and $\rho$ with an untrained T82 from 0.20 to 0.12 (Figures~\ref{fig:checkpoints_t82_t60} and~\ref{fig:checkpoints_t60_t82}). So the two training runs converge on each other (Figure~\ref{fig:checkpoints_surface}). This rules out the alternative that training increases a network's alignment with any generic network that takes a chess board as input.

As shown in both figures, the one-hot board is most aligned with the network at early checkpoints and becomes much less aligned over time, though still more than an untrained network. This is confirmed with more detailed comparisons of the one-hot control with the other models in Figures~\ref{fig:alignment_matrix} and~\ref{fig:alignment_mds_middle}. So, as the networks train, they move away from the one-hot board while moving toward each other, so shared input can't explain the rising agreement.

\FloatBarrier

\section{Limitations}
\label{sec:limitations}

\emph{Confounded strength and training.} Strength, training time, and scale rise together, so we cannot cleanly attribute convergence to capability alone. The Leela T82 Early and Maia 2400 pair controls for strength but is a single matched pair. The ranking of blunder-probe AUC against strength (rank correlation +0.98) uses only nine models, three of which are one Maia network conditioned on different Elo inputs and are not independent. 

\emph{Limited and non-independent model set.} Several models share training data or lineage: T82 and BT4 use the same self-play games, which likely inflates their alignment ($\rho$ = 0.73). Leela CNN and T82 are both self-play-trained despite differing in architecture and data. Only Leela provides public training checkpoints, so the trajectory results cover one family and one run per architecture, with no seed variation. We also cannot say whether T82's decreasing alignment with Maia 2400, and with DSC 150M in preliminary runs, reflects the human data they were trained on, a general divergence at superhuman strength, or something specific to Leela, since we did not run the checkpoints against a strong model outside the Leela family.

\emph{Searchless.} Our Searchless implementation has not been independently verified as thoroughly as our other implementations.

\emph{Alignment metric choices.} We measure $\rho$ only at the middle layer, with $k$ mutual nearest neighbors (k = 10, n = 1,000), and the one-hot board only partly controls for shared input. Neighbor overlap is sensitive to these choices. We chose it because CKA was dominated by one-hot-board signal at the middle layers, but we did not exhaustively test other metrics or layers. Absolute $\rho$ values are moderate (0.42 to 0.73) and one pairing, Leela T82 Early with Leela CNN, does not exceed the one-hot board baseline, so ``convergence'' here means similarity above the input baseline.

\citet{groger2026aristotelian} show that  global CKA convergence largely collapses after calibrating for width, depth and multiple comparisons.  In addition, CKA is dominated by highest-variance directions.  

Mutual $k$-nearest-neighbor overlap still works because its null baseline for independence is $\frac{k}{n-1}$ for neighborhood size \(k\) and sample size \(n\), which is independent of embedding dimension $d$. This mitigates high-dimensional hubness \citep{radovanovic2010hubs}. Hubness is conservative in the sense that it can push the score up slightly. Hubs exist but don't explain the results.  

\emph{Stitching.} The learned linear map is fit only to match activations, so a map trained on move quality could only give better stitched models. Most stitched models (25 of 30) lose more points than their weaker source model, showing representation compatibility but falling short of equivalence. The untrained control is a single architecture (T82) with three seeds. Searchless is excluded from stitching because it takes the position as 77 text tokens rather than 64 squares and scores one move at a time, so its layers do not align with those of the other models.

\emph{Attention-head matching.} Only heads in square-token transformers could be compared, so these results do not extend to the convolutional or text-input models. Three of the four models compared are Leela networks trained on the same self-play games, so Maia against Leela is the only independent comparison, and DSC 150M, which also has square tokens, was not tested. The knight-head match mostly survives shuffling the positions (0.78 of 0.86), so it does not depend on the position.

\section{Discussion}

\vspace{2mm}
\noindent
\textbf{\emph{Blunder decodability follows playing strength.}} Our initial hypothesis, that outcome-trained self-play networks would build distinct, stronger representations for detecting blunders than imitation-trained networks, was falsified. Blunder decodability followed playing strength closely across the models we tested (Section~5.1). This suggests that separating blunders from good moves is a prerequisite of chess competence, regardless of how the loss function is formulated.

\vspace{2mm}
\noindent
\textbf{\emph{Convergent geometry and shared attention heads.}} Beyond blunder decodability, our three structural tests provide converging evidence for the Platonic Representation Hypothesis in chess:

\emph{Stitching:} Because a single learned linear map across all 64 squares suffices to translate between convolutional feature maps and transformer residual streams, both architectures appear to compute compatible intermediate board features at comparable relative depths. An untrained T82 in place of the early layers loses at least 1.02 points per move, far more than any pair of trained models, so the compatibility comes from training. The stitched models that lose the most all include Leela CNN or DSC. We suspect this is a limit of using a single linear map between them.

\emph{Matching attention heads:} At the circuit level, independently trained transformers discover matching functional units. Just as Gabor filters emerge in early layers of vision models \citep{olah2020zoomin, dravid2023rosetta}, piece-movement geometry and high-value piece tracking may be common computational primitives of strong square-token transformers.

The ``knight-move'' and ``queen-tracking'' heads may be considered analogous to induction heads \citep{olsson2022induction}. They may also function like chunks, which are coherent, meaningful units of information formed by grouping smaller, strongly associated elements together. In brains, chunks are formed in the basal ganglia during learning and are used to cluster lower-order features into higher-order concepts \citep{graybiel1998basal}.

\emph{Shared neighbors (see Appendix Figure~\ref{fig:alignment_matrix}):} We suspect the one exception, T82 Early with Leela CNN, arises because T82 Early has the highest similarity of any model with the one-hot board so it is hardest to beat, and Leela CNN has the lowest.

\vspace{2mm}
\noindent
\textbf{\emph{Where imitation and self-play models align and where they diverge.}} The rest of this section interprets measurements reported above. The interpretations are speculative; our experiments do not test them. At comparable skill levels ($\sim$2400 online Elo), human-trained Maia 2400 and self-play Leela T82 Early exhibit high representational alignment ($\rho$ = 0.64, Appendix Figure~\ref{fig:alignment_matrix}) and stitch together losing little (Figure~5). This suggests that human imitating networks and self-play networks rely on substantially overlapping intermediate abstractions, such as knight geometry and queen tracking, to evaluate positions. However, our checkpoint trajectory analysis shows a divergence at superhuman capability: as Leela T82 and Leela CNN train toward superhuman play \citep{silver2017alphazero, monroe2026chessformer}, they converge toward one another, while T82's alignment with Maia 2400 \emph{decreases}.

\emph{This trajectory is compatible with the Platonic Representation Hypothesis.} The Platonic Hypothesis claims that capable models converge on a model of the process that generated their data, so models trained on different data need not converge fully. For self-play networks, that process is the game itself. Maia's data, however, is generated by humans playing chess, so the hypothesis predicts that a human-imitation model shares the structure of the game while also encoding the structure of human play. At matched strength, Maia 2400 and Leela T82 Early are well aligned ($\rho$ = 0.64), and as T82 grows stronger, its alignment with Maia 2400 falls to 0.48. In preliminary runs of T82's checkpoints against our other human-trained model, DSC 150M, the alignment value similarly falls late in training. One possibility is that human-imitation models remain anchored to human perceptual biases and bounded-rationality heuristics \citep{griffiths2020limitations}, which a network not trained on human games, like our self-play network, leaves behind as it grows stronger (see Section~6 for other explanations).

Self-play games may contain regularities that amateur human games lack, and self-play networks continue converging toward deeper, superhuman statistical regularities \citep{schut2025bridging}. Evidence for this hypothesis is found in AlphaZero, which was trained by self-play and achieved superhuman levels of play. In this sense, a model trained on human data occupies a well-aligned subspace along the broader Platonic trajectory of chess intelligence, sharing the game's foundational building blocks while diverging at superhuman strength.

\vspace{2mm}
\noindent
\textbf{\emph{Implications for AI safety.}}
Here, we used chess to study how a network's internals change as it becomes more capable in a checkable domain. If indeed stronger AI models generally converge on similar representations, white-box interpretability tools built for one model may carry over to others. For instance, we might more easily be able to map features like deception across models or reuse steering methods and safety probes between language models through linear maps (just as we stitched a convolutional network and transformer through a linear map). \citet{oozeer2025activation} have already transferred steering vectors between language models, though mostly through nonlinear maps. However, representation convergence may also be a risk because frontier LLMs can have the same biases, which weakens the ability of one model to oversee another. Finally, T82's alignment with the human-imitation model Maia 2400 falls from 0.64 to 0.48 as it becomes superhuman. This may imply that stronger models become harder and harder for people to interpret because they move away from human concepts. Of course, we have only considered small networks in a closed game and it is not immediate how much any of this translates to massive language models.

\vspace{2mm}
\noindent
\textbf{\emph{Human chess cognition.}} Our findings may also bear on how artificial chess representations relate to human expertise. Cognitive science has long established that human chess masters encode the board as relational chunks, attack lines, piece coordination, pawn structures, and tactical motifs, whose perceptual fidelity scales smoothly with Elo rating \citep{degroot1965thought, chase1973perception, gobet1996templates}. Our results show a parallel in artificial networks:
Just as human masters differ from club players in their ability to immediately perceive tactical flaws in candidate moves, internal blunder decodability in neural networks scales with playing strength. When Maia-3 is conditioned on 1000, 1700, and 2400 Elo, its blunder decodability rises in the same order, which may mirror the development of human tactical awareness; we did not test this against human data.

\vspace{2mm}
\noindent
\textbf{\emph{Brain imaging evidence in humans.}} \citet{lopez2025brain} reviewed 25 functional Magnetic Resonance Imaging (fMRI) studies comparing language models with brains with the Platonic Hypothesis in mind, and concluded that ``models and brains may share abstract representational structures.'' In chess specifically, \citet{costantino2026low} found that experts' brains encode how pieces relate to each other more than how the board looks, and that their codes are more compact and lower-dimensional while still keeping fine detail. However, these results are correlational.

\citet{hosseini2024universality} took the next step and chose sentences and images that a group of language or vision models agreed were the most similar or the least similar, and recorded brain responses to them. In both language and vision, individual network models predicted human brain activity significantly better for high-agreement stimuli than for random or low-agreement stimuli.

Our study adds to this converging evidence in favor of the Platonic Hypothesis with the caveat that as the strength of a network model and its level of performance increase, the representation of chess concepts may continue to be refined. fMRI studies of human grandmasters may reveal how far human brains can climb that hierarchy.

\section{Acknowledgements}

This research was supported by NIH Director's Pioneer Award 1DP1NS149613-01.

\nocite{*}
\bibliography{references}
\bibliographystyle{apalike}

\newpage
\appendix
\renewcommand{\thefigure}{A\arabic{figure}}
\renewcommand{\theHfigure}{A\arabic{figure}}
\setcounter{figure}{0}

\section{Appendix}

\begin{figure}[!ht]
  \centering
  \includegraphics[width=0.49\textwidth]{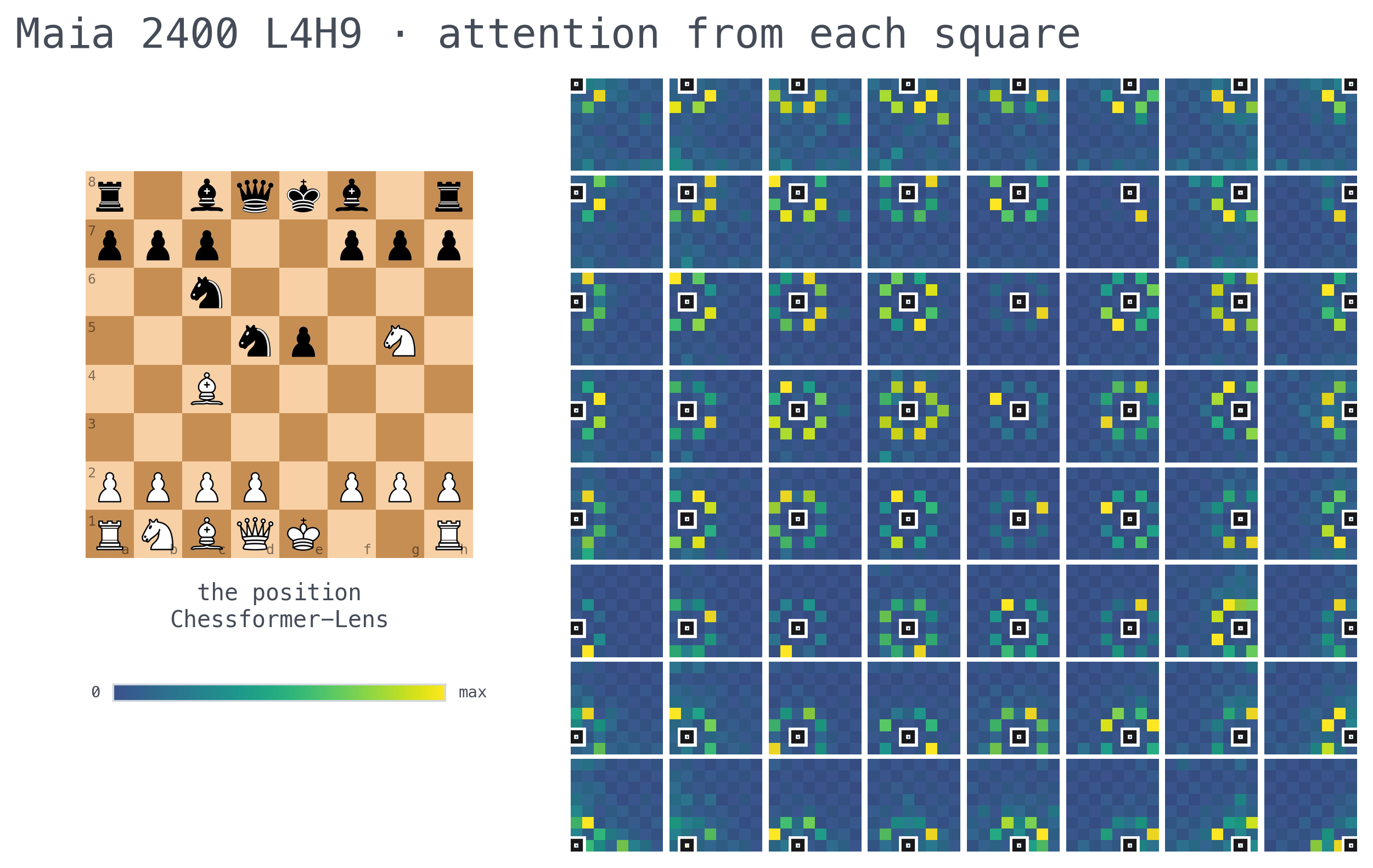}
  \hfill
  \includegraphics[width=0.49\textwidth]{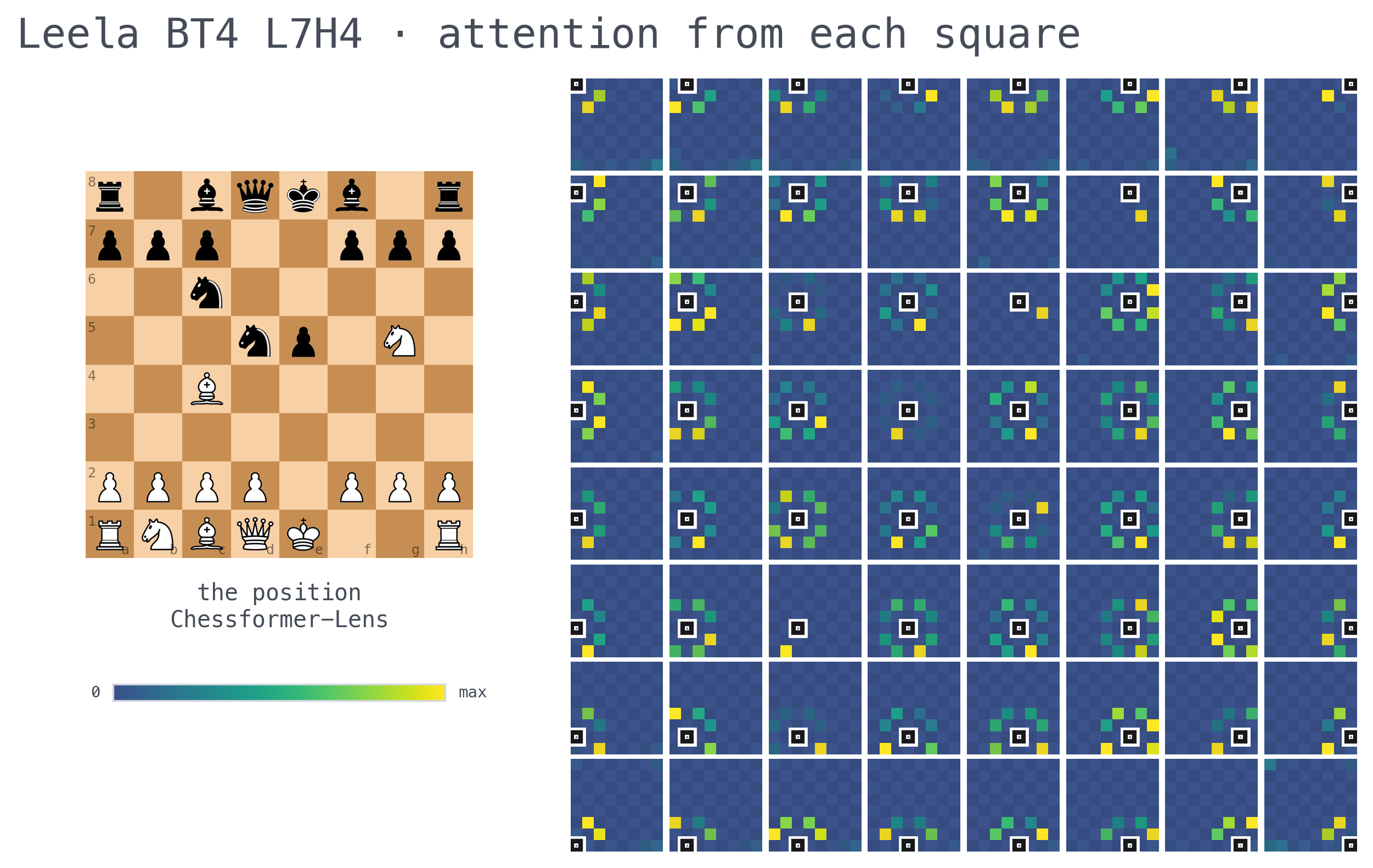}
  \caption{The knight heads Maia 2400 L4H9 and Leela BT4 L7H4, drawn as in the queen heads in Figure~\ref{fig:queen_heads}. On this position the two maps correlate 0.80, and 55\% of their attention is allocated to the same square pairs.}
  \label{fig:knight_heads}
\end{figure}

\subsection{The models represent positions similarly}

\begin{figure}[!ht]
  \centering
  \includegraphics[width=0.55\textwidth]{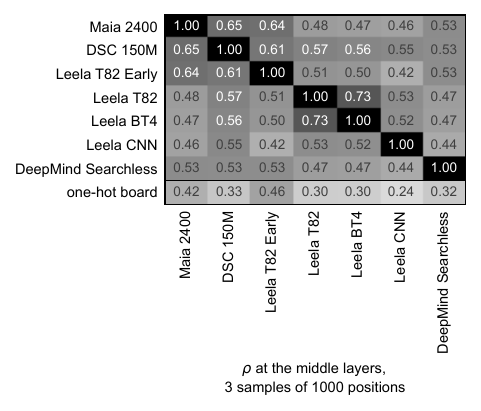}
  \caption{A matrix of results for representational alignment between two models, compared to the one-hot board. Out of 21 pairs of models, only one has a higher score with the one-hot board (Leela CNN-Leela T82 Early). }
  \label{fig:alignment_matrix}
\end{figure}

\begin{figure}[!ht]
  \centering
  \includegraphics[width=0.5\textwidth]{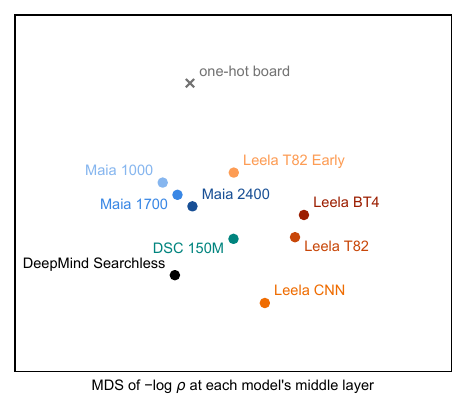}
  \caption{Models plotted on a plane, using multi-dimensional scaling of similarity from the matrix in Figure~\ref{fig:alignment_matrix} as a distance metric ($-\log \rho$). The one-hot board control sits far from every model, so all of the models cluster together on a global level. Within that cluster, models close in strength loosely group together.}
  \label{fig:alignment_mds_middle}
\end{figure}

We take the following models: ``Maia 2400'', ``DSC 150M'', ``Leela T82 Early'', ``Leela T82'', ``Leela BT4'', ``Leela CNN'', ``DeepMind Searchless,'' and measure their representational alignment, $\rho$, using methods from the original Platonic Representation Hypothesis paper, shown as a matrix in Figure~\ref{fig:alignment_matrix} and as a Multidimensional Scaling  (MDS) plot, which preserves distances, in Figure~\ref{fig:alignment_mds_middle}.  The one-hot board does not cluster with the models.

The test is whether the models represent the same positions in their high-dimensional embedding space similarly, using a metric of shared neighbors from $k$ nearest neighbors. The full method is described in Methods.

At their middle layers, all but one of the 21 model pairs share more nearest-neighbor positions than either model shares with the one-hot board, including pairs that set a convolutional network (Leela CNN) against square-token transformers and against a transformer that takes the position as text. The exception is T82 Early with Leela CNN (0.42 against an input one-hot baseline of 0.46).

This agreement holds as well on shuffled boards and illegal positions. For the shuffled board, we take care to only permute the middle 48 squares and the first and last ranks separately to avoid strange pawn positions. The position can be illegal if, for instance, the king can be captured. On average the 21 model pairs share 0.53 of their neighbors on real positions, 0.54 when the shuffled position is legal, and 0.56 when the shuffled position is illegal.

\FloatBarrier
\input{tables/models_table}

\end{document}

%% file: tables/models_table.tex
\begin{sidewaystable}
\caption{What each model was trained on and to predict, its architecture, size, strength, and why it is included.}
\label{tab:models}
\centering
\footnotesize
\renewcommand{\arraystretch}{1.25}
\newcolumntype{L}[1]{>{\raggedright\arraybackslash}p{#1}}
\begin{tabular}{L{1.05in} L{1.25in} L{1.3in} L{1.4in} L{0.95in} L{0.45in} L{1.4in}}
\toprule
Model & Trained on & Trained to predict & Architecture & Size & Points lost per move & Role in this study \\
\midrule
Maia-3 \citep{monroe2026chessformer}, Elo input 2400 \newline \textit{human imitation} & human blitz games on Lichess & the human's move, to mimic human
play across skill levels; plus a win/draw/loss estimation & bidirectional encoder over the 64 board squares;
``semantic'' and ``geometric'' GAB attention & 8 layers $\times$ 512, 23M parameters & 0.30 & the human-games model;
at this rating input it matches the early T82 checkpoint in strength \\
DSC 150M \newline \textit{human imitation} & human games on Lichess with both players above 2200 Elo, and over-the-board master games & the human's
move; plus win/draw/loss & encoder over the 64 squares, an independent rebuild of Maia-3's design & 16 layers
$\times$ 1024, 151M parameters & 0.26 & separates what is true of human-trained models from what is only true of
Maia \\
Leela T82 final checkpoint \newline \textit{supervised on self-play games} & Leela self-play games from the T80 run & the search's move distribution and the game's
result & encoder over the 64 squares, with an attention bias computed from the whole position (smolgen) & 15 layers
$\times$ 768, 95M parameters & 0.12 & strong, trained by self-play, with public checkpoints from
across its training \\
Leela T82 Early (step 29,000) \newline \textit{supervised on self-play games} & Leela self-play games from the T80 run & the search's move distribution and the
game's result & encoder over the 64 squares, with an attention bias computed from the whole position (smolgen) &
15 layers $\times$ 768, 95M parameters & 0.28 & as strong as Maia 2400 (0.28 against 0.30 points lost): separates how
a model was trained from how strong it is \\
Leela BT4 \newline \textit{supervised on self-play games} & Leela self-play games from the T80 run after they were played & supervised on the search's move
distribution and the game's result & same as T82 but wider & 15 layers $\times$ 1024, 185M parameters & 0.10 & the
strongest model; same games as T82, so it shows how alike two models are when the data is shared \\
Leela CNN (T60, net 606490) \newline \textit{self-play RL} & its own self-play games from 2019 to 2022 & the search's move distribution and the
game's result & convolutional residual network over the 8 $\times$ 8 board & 24 blocks $\times$ 320 filters, 47M
parameters & 0.20 & a different architecture of a CNN with different data than other Leela's \\
\addlinespace[6pt]
DeepMind Searchless (136M; \citealp{ruoss2024grandmaster}) \newline \textit{engine distillation} & 10 million Lichess games with every move scored by
Stockfish 16 & Stockfish's win probability for a given move & decoder-only transformer over the position as 77 text
characters plus one move & 8 layers $\times$ 1024, 136M parameters & 0.12 & different in labels, tokens and
objective, while as strong as T82 \\
\bottomrule
\end{tabular}
\end{sidewaystable}